%% file: main.tex
\documentclass{article}
\usepackage{iclr2027_conference,times}

\input{math_commands.tex}

\usepackage{hyperref}
\usepackage{url}

\usepackage[utf8]{inputenc}
\usepackage[T1]{fontenc}
\usepackage{hyperref}
\usepackage{url}
\usepackage{booktabs}
\usepackage{amsfonts}
\usepackage{nicefrac}
\usepackage{microtype}
\usepackage[table]{xcolor}
\usepackage{multirow}
\usepackage{adjustbox}
\usepackage{amsmath}
\usepackage{algorithm}
\usepackage{algpseudocode}
\usepackage{ulem}

\title{ResKV-Tree: Residual KV-Caching Tree For Streaming Video Understanding}

\author{Qizhong Tan\textsuperscript{1}, Zhuotao Tian\textsuperscript{1,}\thanks{Corresponding authors.}\hphantom{$^{\thefootnote}$}, Jun Yu\textsuperscript{1}, Guangming Lu\textsuperscript{1}, Wenjie Pei\textsuperscript{1,2,}\footnotemark[\value{footnote}]\\
\textsuperscript{1}Harbin Institute of Technology, Shenzhen\quad \textsuperscript{2}Peng Cheng Laboratory
}

\iclrfinalcopy

\begin{document}
\maketitle
\input{sec/0_abstract}
\input{sec/1_introduction}
\input{sec/2_related_work}
\input{sec/3_method}
\input{sec/4_experiments}
\input{sec/5_conclusion}

\input{sec/6_statement}
\bibliography{main}
\bibliographystyle{iclr2027_conference}

\input{sec/7_supplementary_material}

\end{document}

%% file: math_commands.tex
\usepackage{amsmath,amsfonts,bm}

\def\eqref#1{equation~\ref{#1}}

\def\1{\bm{1}}

\DeclareMathAlphabet{\mathsfit}{\encodingdefault}{\sfdefault}{m}{sl}
\SetMathAlphabet{\mathsfit}{bold}{\encodingdefault}{\sfdefault}{bx}{n}

%% file: sec/0_abstract.tex
\begin{abstract}
Streaming video understanding requires storing historical evidence for questions that are unknown when frames arrive, making it essential to reduce memory redundancy while preserving potentially useful details. Existing methods rely on granularity-agnostic storage that compresses all evidence uniformly, making it difficult to preserve information at different granularities. To address this, we propose Residual KV-Caching Tree (\textbf{ResKV-Tree}), a hierarchical KV-caching structure for effective and efficient evidence retrieval. During the construction of ResKV-Tree, we select nodes to merge based on semantic similarity, temporal proximity, and evidence saliency, then apply KV non-maximum suppression (KV-NMS) to remove redundant KV pairs using key-based saliency estimation and value-based redundancy suppression. To form the hierarchical structure, we recursively promote salient KV pairs to parent nodes and keep residual ones in children. During question answering, best-first search is employed to explore hierarchical paths starting from the roots and efficiently retrieve relevant evidence at different granularities. Extensive evaluations on two streaming and three offline video understanding benchmarks demonstrate the superiority of ResKV-Tree over baselines and recent methods across three different backbones. Our code is available at \url{https://github.com/qizhongtan/ResKV-Tree}.
\end{abstract}

%% file: sec/1_introduction.tex
\section{Introduction}\label{sec:introduction}

Video large language models (Video LLMs) have made substantial progress in understanding pre-recorded videos~\citep{llava-onevision,llava-video,bai2025qwen25vl,bai2025qwen3}. Streaming video understanding extends this setting to questions that arrive at arbitrary times, requiring answers to be grounded in the video observed so far~\citep{lin2024streamingbench,li2025ovobench}. Because future questions are unknown when frames arrive, details that appear unimportant during encoding may later become essential evidence. Meanwhile, nearby frames and recurring events introduce redundancy within and across video segments. Streaming memory must therefore reduce redundancy while preserving potentially useful details for future questions.

\begin{figure}[t]
    \centering
    \includegraphics[width=\textwidth]{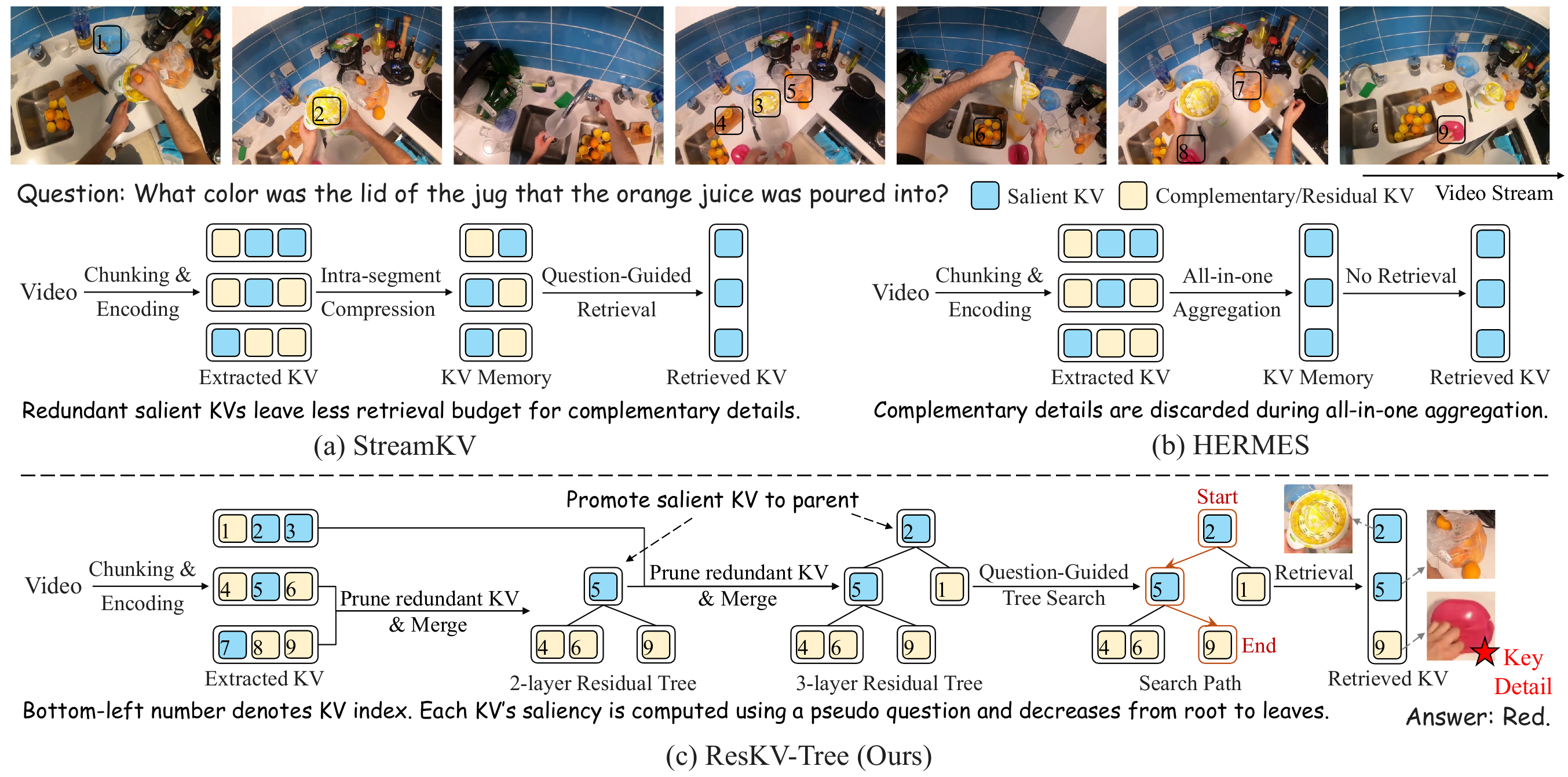}
    \vspace{-8pt}
    \caption{Comparison of KV memory designs for streaming video understanding. Numbers overlaid on the frames denote the locations corresponding to the indexed KV pairs. (a) StreamKV~\citep{chen2026streamkv} compresses segments independently, allowing repeated salient KV pairs to consume the retrieval budget and leave the lid color detail unretrieved. (b) HERMES~\citep{zhang2026hermes} aggregates history in unified storage, where the lid color detail is discarded rather than retained at a separately accessible level. (c) Our ResKV-Tree builds a hierarchical caching structure by suppressing redundant KV pairs, promoting salient evidence to parents, and retaining complementary details in residual children. Question-guided tree search gathers evidence across levels, combining the salient juicing and pouring evidence with the residual lid color detail to correctly answer \textit{Red}.}
    \label{fig:teaser}
\end{figure}

Existing streaming methods maintain visual-feature memories~\citep{yao2025timechatonline,zhang2025flash,zeng2026streamforest} or reuse historical Key-Value pairs through retrieval and compression~\citep{di2025streaming,ning2025livevlm,chen2026streamkv,xiao2026mukv,zhang2026hermes}. Figure~\ref{fig:teaser} illustrates the caching and retrieval challenge with the question: \textit{What color was the lid of the jug that the orange juice was poured into?} Correct answering requires linking the salient juicing and pouring events (KV pairs 2 and 5) to a less salient visual detail: the jug's red lid (KV pair 9). Effective memory management must reduce redundancy while preserving both salient events and complementary fine-grained details for future questions.

To address this challenge, existing methods have explored different memory compression strategies. For example, segment-wise compression methods such as StreamKV~\citep{chen2026streamkv} reduce intra-segment redundancy but leave inter-segment redundancy unaddressed because each segment is compressed independently. The remaining repeated content can consume the retrieval budget and leave necessary details outside the answering context, as illustrated in Fig.~\ref{fig:teaser} (a). On the other hand, progressive aggregation mechanisms (e.g., HERMES~\citep{zhang2026hermes}) can alleviate inter-segment redundancy by consolidating history into a fixed-size cache. However, repeatedly compressing the accumulated history to fit this budget can sacrifice complementary details needed for future questions, making them unavailable for answering, as illustrated in Fig.~\ref{fig:teaser} (b). Both approaches adopt granularity-agnostic unified storage, without explicitly separating salient evidence and complementary details into different caching levels. These limitations motivate our central question: \textit{How can we construct a hierarchical caching structure that reduces both intra- and inter-segment redundancy and preserves evidence at different granularities to support effective and efficient evidence retrieval?}

\paragraph{Our solution.}
To address this question, we propose \textbf{ResKV-Tree (Residual KV-Caching Tree)}, a hierarchical KV-caching structure for effective and efficient evidence retrieval. During tree construction, ResKV-Tree selects nodes to merge based on semantic similarity, temporal proximity, and evidence saliency. To reduce intra- and inter-segment redundancy, each merge applies KV non-maximum suppression (KV-NMS), combining key-based saliency estimation with value-based redundancy suppression. The retained evidence is then partitioned by promoting salient KV pairs to a parent node and preserving complementary details in residual children, as illustrated in Fig.~\ref{fig:teaser} (c). Repeating this process forms a recursively residual hierarchy that keeps salient evidence closer to the roots and preserves less salient but complementary details in residual children. When a question arrives, ResKV-Tree gathers evidence through question-guided best-first search, starting from the roots and selectively expanding relevant residual children. This search combines salient parent evidence with question-relevant residual details to form a compact cache for question answering.

Our contributions are threefold:
\begin{itemize}
    \item We introduce ResKV-Tree, a hierarchical KV-caching structure for effective and efficient evidence retrieval. It uses recursive residual partitioning to preserve salient evidence and complementary details at different levels for question-guided retrieval.

    \item We propose KV-NMS, which combines key-based saliency estimation with value-based redundancy suppression to remove intra- and inter-segment redundancy while preserving complementary evidence.

    \item Extensive evaluations on two streaming and three offline video benchmarks demonstrate consistent improvements across three different backbones, with ablation studies further validating the effectiveness of our key components.
\end{itemize}

%% file: sec/2_related_work.tex
\section{Related Work}
\label{sec:related_work}

\paragraph{Streaming video understanding.}
Streaming video understanding requires answering questions that can arrive at any time based on the video observed so far. Streaming-specific training supports temporally aligned dialogue and proactive interaction~\citep{videollm-online,qian2025dispider,wang2025streambridge,xia2026streaming}, while visual memories, reasoning traces, and latent states extend access to historical context~\citep{zhang2025flash,zeng2026streamforest,liu2026thinking,ge2026should}. Training-free alternatives reuse historical KV through question-guided retrieval~\citep{di2025streaming,ning2025livevlm,chen2026streamkv} or maintain a compact cache for direct answering~\citep{zhang2026hermes,shen2026simple}. Our work focuses on efficient KV compression and storage through KV-NMS and a residual KV tree representation, suppressing redundant content while preserving complementary details for question-guided retrieval and reuse.

\paragraph{Streaming memory construction and retrieval.}
Streaming video understanding relies on a continually updated memory that preserves historical evidence for future questions. LiveVLM~\citep{ning2025livevlm} compresses KV through attention-guided positional bucketing and retrieves pages using position-agnostic keys. MuKV~\citep{xiao2026mukv} compresses segment-, frame-, and patch-level KV using attention and frequency signals for semi-hierarchical retrieval. StreamKV~\citep{chen2026streamkv} compresses KV within semantic segments for retrieval. HERMES~\citep{zhang2026hermes} maintains a fixed-size cache through KV pair selection and summary aggregation. These approaches highlight a central challenge in streaming memory: preserving access to fine-grained historical details while limiting redundant evidence during retrieval. To address this, ResKV-Tree organizes salient and complementary KV pairs into non-overlapping parent and child sets, enabling question-guided retrieval of both representative evidence and fine-grained details.

%% file: sec/3_method.tex
\section{Method}
\label{sec:method}

\begin{figure}[t]
    \centering
    \includegraphics[width=\textwidth]{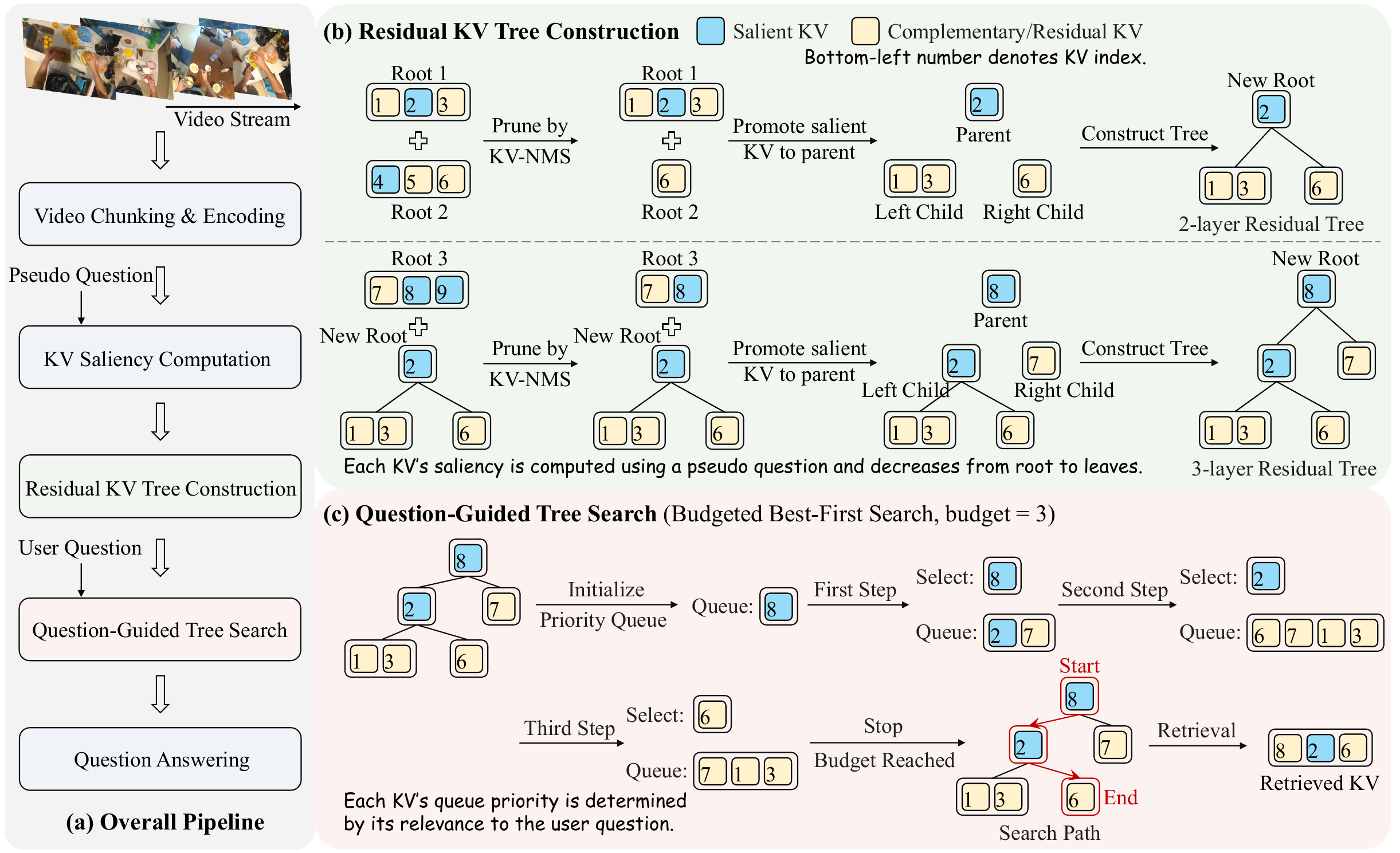}
    \vspace{-6pt}
    \caption{Overview of ResKV-Tree for hierarchical KV caching and evidence retrieval. (a) The pipeline consists of five main steps. A pseudo question provides saliency scores for residual tree construction, while the user question guides evidence retrieval for answer generation. (b) Each merge applies KV-NMS to the selected roots, promotes salient KV pairs to a new parent, and retains complementary KV pairs in residual children. (c) Question-guided best-first search uses a priority queue to retrieve KV pairs, with priorities determined by their relevance to the user question, and stops when the budget is reached.}
    \label{fig:framework}
\end{figure}

ResKV-Tree is a hierarchical KV-caching structure for effective and efficient evidence retrieval in streaming video understanding. As shown in Figure~\ref{fig:framework}, ResKV-Tree has two core components: Residual KV Tree Construction and Question-Guided Tree Search.

\subsection{Overall Pipeline}
As illustrated in Fig.~\ref{fig:framework} (a), we first encode incoming video chunks into KV pairs using a frozen video language model and compute their saliency scores with a fixed pseudo question. During Residual KV Tree Construction (see Fig.~\ref{fig:framework} (b)), each layer organizes historical KV pairs into residual KV trees by recursively selecting roots to merge, suppressing redundant KV pairs, and partitioning retained evidence between a salient parent and residual children. Figure~\ref{fig:algorithm} details the merge criteria and KV-NMS operator. When a user question arrives, Question-Guided Tree Search retrieves relevant KV pairs through a shared priority queue under a historical KV budget, as shown in Fig.~\ref{fig:framework} (c). The retrieved KV pairs are assembled with the text prefix for answer generation.

\paragraph{Video chunking and encoding.}
We divide the observed video into chunks of $F$ sampled frames for KV extraction. For every Transformer layer $\ell$, we extract keys before rotary position embedding (RoPE) and their corresponding values. Storing pre-RoPE keys enables semantic retrieval without interference from positional embeddings, and the positional embeddings will be reapplied to the retrieved keys before final question answering. Each layer maintains its own residual KV trees $\mathcal{T}_\ell$, allowing merge decisions and retrieved evidence to vary across layers.

\paragraph{KV saliency computation.}
After video encoding, we compute KV saliency using a fixed prompt \textit{What happens in the video?} as the pseudo question. For a text query $x$, a forward pass conditioned on the fixed prefix yields pre-RoPE queries, which are averaged over its text tokens to obtain $\bar{\mathbf{q}}_{\ell,h}$ for query head $h$. The saliency of KV pair $i$ is computed by averaging query-key cosine similarities across query heads:
\begin{equation}
    s_{\ell,i}
    = \frac{1}{H_q}\sum_{h=1}^{H_q}
    \cos\!\left(\bar{\mathbf{q}}_{\ell,h},\mathbf{k}_{\ell,h,i}\right),
    \label{eq:token_saliency}
\end{equation}
where $H_q$ is the number of query heads and $\mathbf{k}_{\ell,h,i}$ is the key of KV pair $i$ corresponding to query head $h$ in layer $\ell$. For simplicity, we omit the layer index $\ell$ and write $s_i$ for $s_{\ell,i}$ in the content below.

\subsection{Residual KV Tree Construction}
\label{sec:residual_construction}

\begin{figure}[t]
    \centering
    \includegraphics[width=\textwidth]{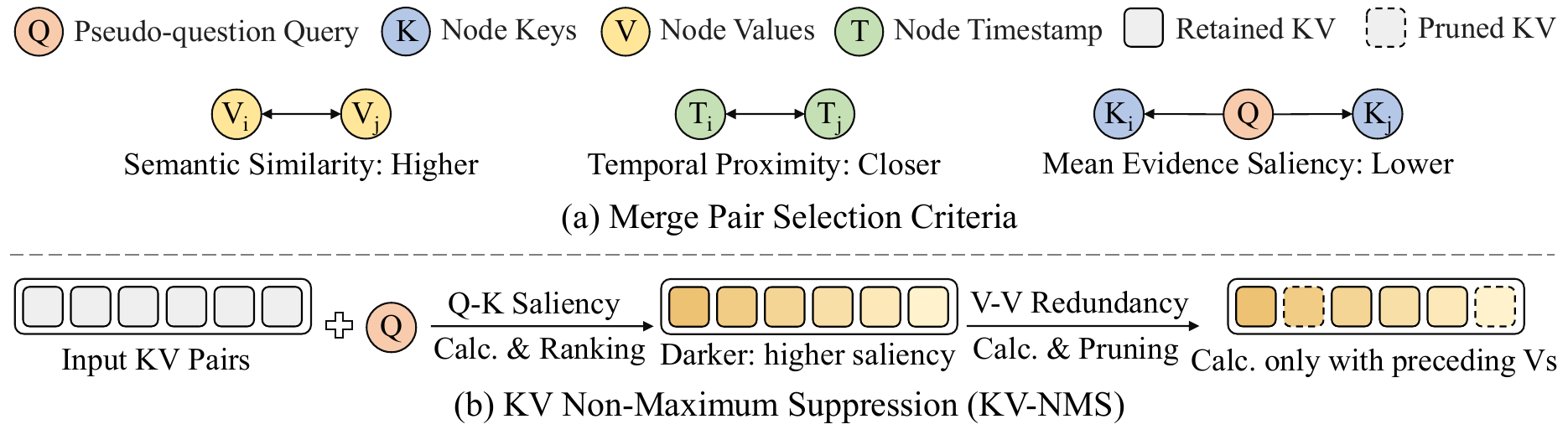}
    \vspace{-10pt}
    \caption{(a) Merge pair selection criteria, which favor roots with higher value-based semantic similarity, closer temporal positions, and lower mean pseudo-question saliency. (b) KV pairs are ranked by Q-K saliency, with darker shading indicating higher scores. Each value is compared only with preceding values in this order to compute V-V redundancy. KV pairs with the highest redundancy are pruned to meet the retention target.}
    \label{fig:algorithm}
\end{figure}

With the extracted KV pairs and their saliency scores, we build residual KV trees through recursive merging. Fig.~\ref{fig:framework} (b) illustrates two successive merges: the first forms a parent with residual children, and the second merges this root with another root while preserving the existing descendants. Each merge combines two core operations, KV-NMS pruning and salient KV promotion, to form the residual tree structure. The roots participating in a merge are selected using the criteria in Fig.~\ref{fig:algorithm} (a), and their current KV pairs are pruned using Fig.~\ref{fig:algorithm} (b).

\paragraph{Merge pair selection.}
Each layer maintains at most $N$ trees. Whenever inserting a leaf exceeds this limit, we select two roots to merge using the criteria in Fig.~\ref{fig:algorithm} (a). Let $\mathcal{I}_n$ index the KV pairs currently held by node $n$, and let $\mathbf{v}_i$ concatenate the values of KV pair $i$ across KV heads. A node's semantic descriptor and mean saliency are $\mathbf{z}_n=|\mathcal{I}_n|^{-1}\sum_{i\in\mathcal{I}_n}\mathbf{v}_i$ and $\bar{s}_n=|\mathcal{I}_n|^{-1}\sum_{i\in\mathcal{I}_n}s_i$. For a node spanning the frame interval $[a_n,b_n)$, its temporal midpoint is normalized over the current roots as $\tilde{t}_n=((a_n+b_n)/2-a_{\min})/\max(1,b_{\max}-a_{\min})$, where $a_{\min}$ and $b_{\max}$ are their earliest start and latest end. For a candidate pair $(n,m)$, we minimize
\begin{equation}
    J(n,m)=\lambda_D\bigl(1-\cos(\mathbf{z}_n,\mathbf{z}_m)\bigr)
    +\lambda_T\exp\!\left(\frac{|\tilde{t}_n-\tilde{t}_m|}{\tau}\right)
    +\lambda_S\frac{\bar{s}_n+\bar{s}_m}{2},
    \label{eq:merge_cost}
\end{equation}
where $\lambda_D,\lambda_T,\lambda_S$ balance the three criteria and $\tau$ controls temporal sensitivity. This favors merging semantically similar, temporally close, and less salient roots, keeping distinctive or highly salient evidence closer to the roots for earlier retrieval. Note that root pairs from temporally non-adjacent chunks may also be selected.

\paragraph{KV non-maximum suppression.}
We pool the $L$ KV pairs held by the selected roots and apply KV-NMS to suppress intra- and inter-chunk redundancy (Fig.~\ref{fig:algorithm} (b)). Let $\pi$ sort these pairs by descending pseudo-question saliency $s_i$. The redundancy of each pair is its maximum value similarity to preceding pairs:
\begin{equation}
    d_r=\max_{u<r}
    \cos\!\left(\mathbf{v}_{\pi(r)},\mathbf{v}_{\pi(u)}\right)
    \quad (r>1),
    \qquad d_1=-\infty.
    \label{eq:kv_nms}
\end{equation}
We discard the $\lfloor\alpha L\rfloor$ pairs with the highest redundancy scores, retaining $L'=L-\lfloor\alpha L\rfloor$ pairs, where $\alpha$ is a hyperparameter controlling the pruning ratio. Saliency thus determines the comparison order, while value redundancy determines removal, allowing less salient but complementary KV pairs to survive. Algorithm~\ref{alg:kv_nms} in Appendix~\ref{sec:algorithms} details the KV-NMS procedure.

\paragraph{Salient promotion and residual retention.}
Let $\mathcal{I}_r$ be the index set retained by KV-NMS, with size $L'$. At each merge, the $\lfloor\beta L'\rfloor$ retained KV pairs with the highest pseudo-question saliency form the parent set $\mathcal{P}$, where $\beta$ is a hyperparameter controlling the promotion ratio. The remaining retained KV pairs return to their source nodes as residual sets:
\begin{equation}
    \mathcal{R}_n=(\mathcal{I}_r\cap\mathcal{I}_n)\setminus\mathcal{P},
    \qquad
    \mathcal{R}_m=(\mathcal{I}_r\cap\mathcal{I}_m)\setminus\mathcal{P}.
    \label{eq:residual_partition}
\end{equation}
Here, $\mathcal{I}_r\cap\mathcal{I}_n$ selects the KV pairs from node $n$ that survive KV-NMS, and subtracting $\mathcal{P}$ removes those promoted to the parent, leaving the residual set $\mathcal{R}_n$. The same operation defines $\mathcal{R}_m$ for node $m$. The new parent replaces the two roots, which become its residual children and retain their existing descendants. This partition defines the recursively residual organization of ResKV-Tree, with salient KV pairs in parents and complementary KV pairs in residual children, stored without duplication and separately retrievable. In Fig.~\ref{fig:framework} (b), the first merge prunes KV pairs 4 and 5, promotes KV pair 2, and leaves $\{1,3\}$ and 6 in the residual children. The next merge prunes KV pair 9 and promotes KV pair 8, leaving KV pairs 2 and 7 as residual children while preserving the descendants of KV pair 2. The complete residual KV tree construction procedure is provided in Algorithm~\ref{alg:residual_construction} in Appendix~\ref{sec:algorithms}.

\subsection{Question-Guided Tree Search}
\label{sec:question_retrieval}

The residual trees organize salient KV pairs in parent nodes and complementary evidence in residual children. To retrieve question-relevant evidence within a historical KV budget $B$, we perform question-guided tree search. Given a user question $x$, we compute the relevance of each KV pair to $x$ using Equation~\ref{eq:token_saliency} and score each node by averaging these relevance scores.

Each layer performs an independent best-first search, with all roots initially placed in a shared priority queue. At each step, we select the highest-scoring node and collect its KV pairs. If the accumulated count is below $B$, we score its children and insert them into the queue. The search stops when the count reaches $B$ or the queue is empty. This procedure allows question-relevant residual evidence to take priority over other queued nodes, combining salient parent KV pairs with complementary details relevant to the question. After retrieval, we sort the selected KV pairs by their source temporal coordinates and reapply RoPE to the keys using compact positions reconstructed from their source coordinates. These KV pairs are then assembled with the user question to form a compact KV cache for answer generation. Algorithm~\ref{alg:question_retrieval} in Appendix~\ref{sec:algorithms} details the retrieval procedure.

%% file: sec/4_experiments.tex
\section{Experiments}
\label{sec:experiments}

\subsection{Experimental Setup}
\label{sec:experimental_setup}

We evaluate ResKV-Tree on both streaming and offline video understanding benchmarks using LLaVA-OneVision-7B~\citep{llava-onevision}, Qwen2.5-VL-7B~\citep{bai2025qwen25vl}, and Qwen3-VL-8B~\citep{bai2025qwen3} as backbones. For streaming video understanding, we use the Real-Time Visual Understanding subset of StreamingBench~\citep{lin2024streamingbench} and the Real-Time Visual Perception and Backward Tracing subsets of OVO-Bench~\citep{li2025ovobench}. At each question timestamp, the model can access only the video content observed up to that point. For offline video understanding, we use VideoMME~\citep{videomme}, MLVU~\citep{zhou2025mlvu}, and MVBench~\citep{mvbench} to assess temporal understanding across long and short videos. We process videos in 16-frame chunks. Appendix~\ref{sec:implementation_details} provides additional implementation details and the sources of baseline results.

\subsection{Main Results}
\label{sec:main_results}

\begin{table}[t]
\centering
\setlength{\abovecaptionskip}{2pt}
\setlength{\belowcaptionskip}{3pt}
\caption{Accuracy comparison on two streaming benchmarks: StreamingBench and OVO-Bench. Real-Time and Backward denote Real-Time Visual Perception and Backward Tracing, respectively. Best results within each backbone group are in bold.}
\label{tab:streaming}
\resizebox{0.9\textwidth}{!}{
\begin{tabular}{lccccc}
\toprule
\multirow{2}{*}{Model} & \multirow{2}{*}{\#Frames} & \multirow{2}{*}{StreamingBench} & \multicolumn{3}{c}{OVO-Bench} \\
& & & Real-Time & Backward & Avg. \\
\midrule
\multicolumn{6}{c}{\textit{Offline MLLMs}} \\
\midrule
InternVL-V2-8B~\citep{chen2024internvl} & $-$ & 63.72 & 60.73 & 44.00 & 52.37 \\
Qwen2-VL-7B~\citep{wang2024qwen2vl} & 64 & 69.04 & 60.65 & 48.58 & 54.62 \\
LLaVA-Video-7B~\citep{llava-video} & 64 & $-$ & 63.34 & 41.68 & 52.51 \\
LongVU-7B~\citep{longvu} & 1 fps & $-$ & 57.40 & 39.49 & 48.45 \\
\midrule
\multicolumn{6}{c}{\textit{Training-based Online MLLMs}} \\
\midrule
VideoLLM-online-8B~\citep{videollm-online} & 2 fps & 35.99 & 20.79 & 17.73 & 19.26 \\
Flash-VStream-7B~\citep{zhang2025flash} & 1 fps & 23.23 & 29.86 & 25.35 & 27.61 \\
Dispider-7B~\citep{qian2025dispider} & 1 fps & 67.63 & 54.55 & 36.06 & 45.31 \\
TimeChat-Online-7B~\citep{yao2025timechatonline} & 1 fps & 75.36 & 61.90 & 41.70 & 51.80 \\
StreamBridge-7B~\citep{wang2025streambridge} & 1 fps & 77.04 & 71.30 & $-$ & $-$ \\
StreamForest-7B~\citep{zeng2026streamforest} & 1 fps & 77.26 & 61.20 & 52.02 & 56.61 \\
Streamo-7B~\citep{xia2026streaming} & 1 fps & $-$ & 65.98 & 46.10 & 56.04 \\
ThinkStream-3B~\citep{liu2026thinking} & 2 fps & 75.00 & 67.03 & 52.30 & 59.66 \\
\midrule
\multicolumn{6}{c}{\textit{Training-free Offline-to-Online Methods}} \\
\midrule
LLaVA-OV-7B~\citep{llava-onevision} & 64 & 71.34 & 63.06 & 43.64 & 53.35 \\
\hspace{3pt} + ReKV~\citep{di2025streaming} & 0.5 fps & 69.22 & 57.33 & 44.16 & 50.75 \\
\hspace{3pt} + LiveVLM~\citep{ning2025livevlm} & 0.5 fps & 72.92 & $-$ & $-$ & $-$ \\
\hspace{3pt} + StreamKV~\citep{chen2026streamkv} & 0.5 fps & 68.80 & $-$ & $-$ & $-$ \\
\hspace{3pt} + MuKV~\citep{xiao2026mukv} & 0.5 fps & 64.40 & $-$ & $-$ & $-$ \\
\hspace{3pt} + HERMES~\citep{zhang2026hermes} & 0.5 fps & 73.23 & 66.34 & 50.20 & 58.27 \\
\hspace{3pt} + \textbf{Ours} & 0.5 fps & \textbf{74.19} & \textbf{78.03} & \textbf{50.27} & \textbf{64.15} \\
\midrule
Qwen2.5-VL-7B~\citep{bai2025qwen25vl} & 1 fps & 73.31 & 59.90 & 44.65 & 52.28 \\
\hspace{3pt} + HERMES~\citep{zhang2026hermes} & 1 fps & 79.44 & 68.98 & 49.43 & 59.21 \\
\hspace{3pt} + \textbf{Ours} & 1 fps & \textbf{80.48} & \textbf{78.94} & \textbf{53.19} & \textbf{66.06} \\
\midrule
Qwen3-VL-8B~\citep{bai2025qwen3} & 1 fps & 75.66 & 68.21 & 46.42 & 57.32 \\
\hspace{3pt} + HERMES~\citep{zhang2026hermes} & 2 fps & 81.28 & 73.29 & 49.28 & 61.29 \\
\hspace{3pt} + \textbf{Ours} & 1 fps & \textbf{82.20} & \textbf{81.78} & \textbf{56.30} & \textbf{69.04} \\
\bottomrule
\end{tabular}
}
\end{table}

\paragraph{Streaming video understanding.}
Table~\ref{tab:streaming} compares ResKV-Tree with offline MLLMs, training-based online MLLMs, and training-free offline-to-online methods on StreamingBench and OVO-Bench, covering both current-scene understanding and reasoning over previously observed content. Across these evaluations, ResKV-Tree consistently improves over the corresponding base models and outperforms the listed training-free methods using the same backbone. Moreover, its Qwen-based variants even outperform the listed training-based online models on both benchmarks. These results demonstrate the effectiveness of ResKV-Tree in organizing and retrieving existing KV pairs to improve streaming video understanding across different backbones. A detailed breakdown of these results by task is provided in Appendix~\ref{sec:detailed_results}.

\begin{table}[t]
\centering
\setlength{\abovecaptionskip}{2pt}
\setlength{\belowcaptionskip}{3pt}
\caption{Accuracy comparison on three offline video benchmarks: VideoMME, MLVU, and MVBench. Best results within each backbone group are in bold.}
\label{tab:offline}
\resizebox{0.85\textwidth}{!}{
\begin{tabular}{lccccc}
\toprule
Model & \#Frames & VideoMME & MLVU & MVBench & Avg. \\
\midrule
\multicolumn{6}{c}{\textit{Offline MLLMs}} \\
\midrule
InternVL-V2-8B~\citep{chen2024internvl} & 16 & 54.0 & 48.1 & 66.4 & 56.2 \\
LongVA-7B~\citep{zhang2024longva} & 64 & 52.4 & 56.3 & 49.2 & 52.6 \\
Qwen2-VL-7B~\citep{wang2024qwen2vl} & 64 & 63.3 & 64.8 & 67.0 & 65.0 \\
LongVU-7B~\citep{longvu} & 1 fps & 60.6 & 65.4 & 66.9 & 64.3 \\
LLaVA-Video-7B~\citep{llava-video} & 64 & 63.3 & 70.8 & 58.6 & 64.2 \\
\midrule
\multicolumn{6}{c}{\textit{Training-based Online MLLMs}} \\
\midrule
VideoChat-Online-4B~\citep{ov} & $-$ & 54.4 & 60.8 & 65.2 & 60.1 \\
Dispider-7B~\citep{qian2025dispider} & 1 fps & 57.2 & 61.7 & $-$ & $-$ \\
TimeChat-Online-7B~\citep{yao2025timechatonline} & 1 fps & 62.4 & 62.6 & $-$ & $-$ \\
StreamBridge-7B~\citep{wang2025streambridge} & 1 fps & 64.4 & 69.6 & 64.4 & 66.1 \\
StreamForest-7B~\citep{zeng2026streamforest} & 1 fps & 61.4 & 70.0 & 70.2 & 67.2 \\
Streamo-7B~\citep{xia2026streaming} & 1 fps & 67.9 & $-$ & 72.3 & $-$ \\
\midrule
\multicolumn{6}{c}{\textit{Training-free Offline-to-Online Methods}} \\
\midrule
LLaVA-OV-7B~\citep{llava-onevision} & 32 & 58.2 & 64.7 & 56.7 & 59.9 \\
\hspace{3pt} + ReKV~\citep{di2025streaming} & 0.5 fps & 57.7 & 68.5 & 56.8 & 61.0 \\
\hspace{3pt} + LiveVLM~\citep{ning2025livevlm} & 0.5 fps & 59.6 & 68.1 & $-$ & $-$ \\
\hspace{3pt} + MuKV~\citep{xiao2026mukv} & 0.5 fps & 61.2 & 67.8 & $-$ & $-$ \\
\hspace{3pt} + HERMES~\citep{zhang2026hermes} & 0.5 fps & 58.9 & 68.0 & 56.9 & 61.3 \\
\hspace{3pt} + \textbf{Ours} & 0.5 fps & \textbf{61.8} & \textbf{68.8} & \textbf{57.2} & \textbf{62.6} \\
\midrule
Qwen2.5-VL-7B~\citep{bai2025qwen25vl} & 1 fps & 64.5 & 66.9 & 65.0 & 65.5 \\
\hspace{3pt} + HERMES~\citep{zhang2026hermes} & 1 fps & 60.6 & 67.4 & 65.5 & 64.5 \\
\hspace{3pt} + \textbf{Ours} & 1 fps & \textbf{65.9} & \textbf{69.1} & \textbf{68.6} & \textbf{67.9} \\
\midrule
Qwen3-VL-8B~\citep{bai2025qwen3} & 1 fps & 70.5 & 75.8 & 68.2 & 71.5 \\
\hspace{3pt} + \textbf{Ours} & 1 fps & \textbf{72.0} & \textbf{77.6} & \textbf{69.9} & \textbf{73.2} \\
\bottomrule
\end{tabular}
}
\end{table}

\begin{figure}[t]
\centering
\includegraphics[width=0.6\textwidth]{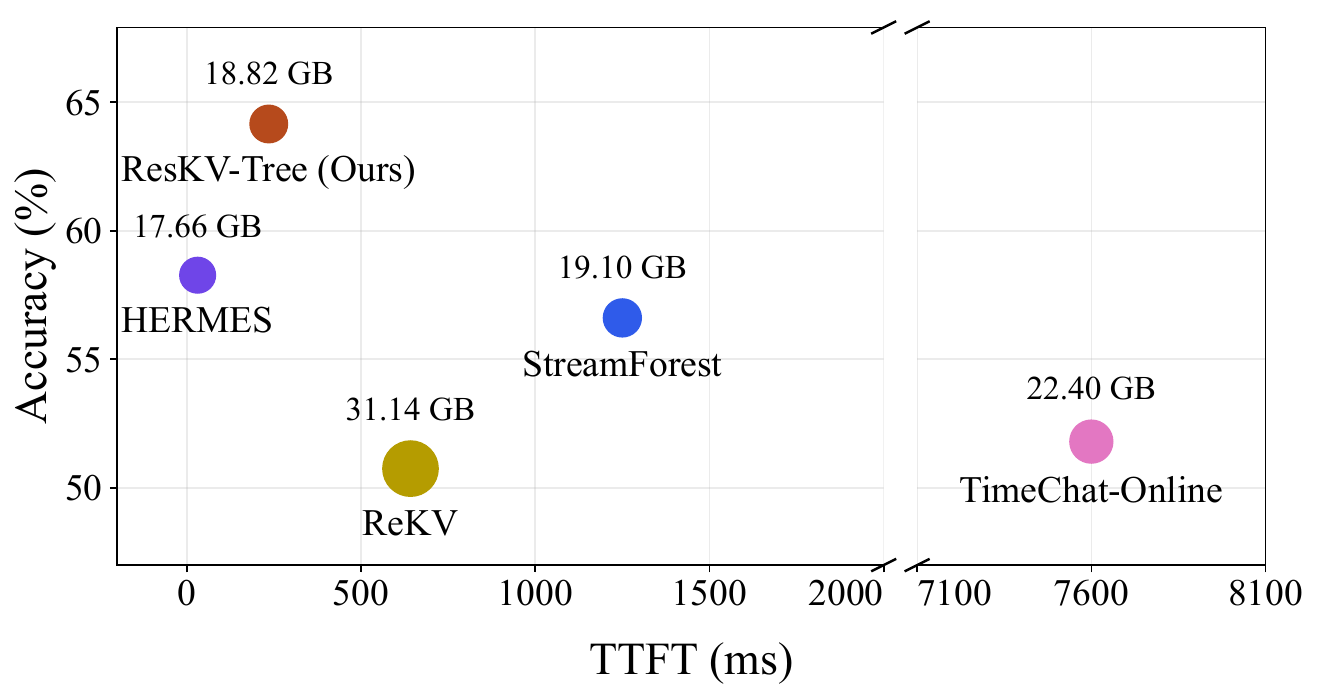}
\caption{Accuracy-efficiency comparison on OVO-Bench. The horizontal and vertical axes show time to first token (TTFT) and accuracy, respectively. Annotations indicate peak GPU memory usage.}
\label{fig:efficiency}
\end{figure}

\paragraph{Offline video understanding.}
To examine whether these benefits extend beyond streaming, we further evaluate ResKV-Tree on VideoMME, MLVU, and MVBench, which cover offline understanding of long and short videos. As shown in Table~\ref{tab:offline}, ResKV-Tree consistently improves over the corresponding base models on all three benchmarks. In particular, the gains on VideoMME and MLVU highlight the value of retaining complementary evidence from video history and retrieving it according to the question. Together with the streaming results, these consistent gains demonstrate the robustness and generalizability of ResKV-Tree across different evaluation settings.

\begin{figure}[t]
\centering
\includegraphics[width=\textwidth]{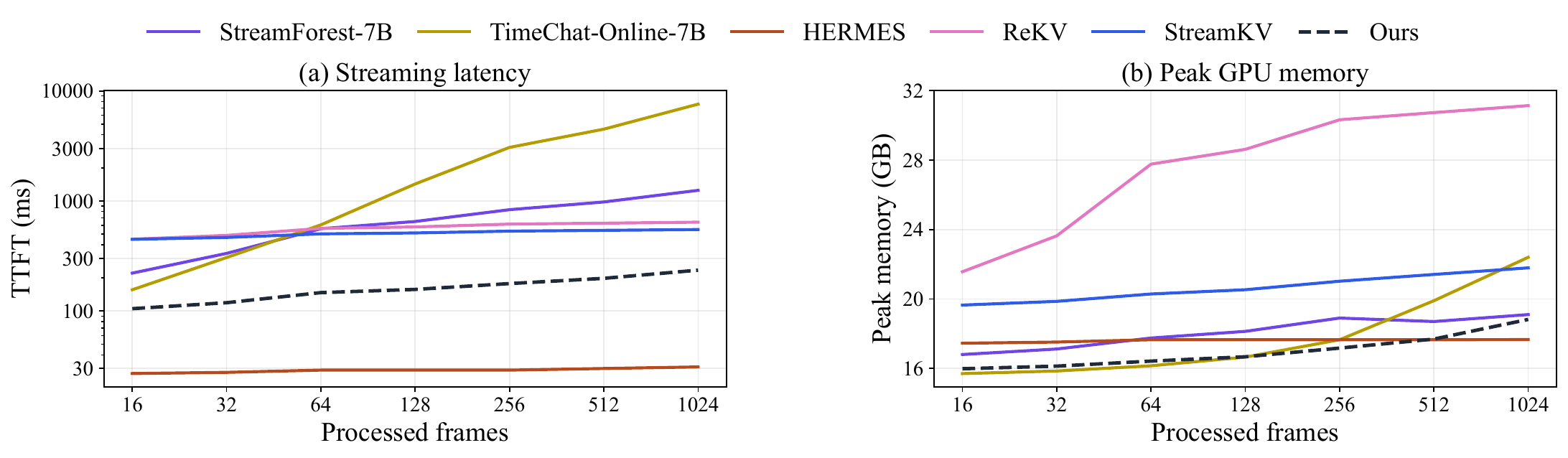}
\vspace{-8pt}
\caption{Efficiency comparison as the number of processed frames increases from 16 to 1024. (a) Time to first token (TTFT), measured from query arrival to the first generated answer token. (b) Peak GPU memory usage. Dashed curves denote our ResKV-Tree.}
\label{fig:efficiency_scaling}
\end{figure}

\paragraph{Efficiency analysis.}
Figure~\ref{fig:efficiency} compares the accuracy-efficiency trade-off between ResKV-Tree and representative streaming methods on LLaVA-OV-7B, with measurements taken after processing 1024 frames in a streaming manner. TTFT (time to first token) measures the latency from query arrival to the generation of the first answer token. ResKV-Tree achieves the highest accuracy while maintaining sub-second TTFT. Compared with HERMES, it improves accuracy by 5.88 percentage points with a slightly longer TTFT and a small increase in peak GPU memory usage. These results demonstrate the value of retaining complementary residual evidence in a searchable tree while retrieving a compact set of KV pairs for low-latency generation. Figure~\ref{fig:efficiency_scaling} further shows that the TTFT and peak GPU memory usage of ResKV-Tree increase modestly with the number of processed frames and remain relatively low compared with other methods. Overall, ResKV-Tree combines strong accuracy with low query latency and modest memory growth as the video stream progresses.

\paragraph{Long-stream processing costs.}
To assess the scalability of ResKV-Tree to hours-long videos, Table~\ref{tab:long_stream_costs} reports processing costs and memory usage for video prefixes up to 16384 frames with LLaVA-OV-7B on an NVIDIA L20 GPU. We randomly select 50 video QA samples, run each sample twice, and average the measurements over these 100 runs. Construction computes saliency, compresses each encoded 16-frame chunk to 512 KV pairs with KV-NMS, and inserts the resulting leaf. Maintenance merges roots when their number exceeds the limit, prunes redundant KV pairs, and partitions the retained pairs between parents and residual children. Search retrieves historical KV pairs for each arriving question. All residual KV pairs remain on the GPU without CPU offloading. Construction and maintenance times per chunk remain relatively stable, whereas search time, stored KV size, and peak GPU memory usage increase with video length. Maintenance incurs no cost at 64 frames because root merging is not yet required.

\begin{table}[t]
\centering
\setlength{\abovecaptionskip}{2pt}
\setlength{\belowcaptionskip}{3pt}
\caption{Processing costs and memory usage of ResKV-Tree across video lengths with LLaVA-OV-7B. Construction and maintenance times are measured per 16-frame chunk, and search time is measured per query.}
\label{tab:long_stream_costs}
\resizebox{0.95\textwidth}{!}{
\begin{tabular}{cccccc}
\toprule
\#Frames & Construction Time & Maintenance Time & Search Time & Stored KV Size & Peak GPU Memory \\
\midrule
64 & 47.3 ms & 0.0 ms & 41.1 ms & 0.11 GB & 16.42 GB \\
256 & 48.6 ms & 192.5 ms & 73.2 ms & 0.22 GB & 17.17 GB \\
1024 & 46.9 ms & 207.8 ms & 129.9 ms & 0.61 GB & 18.82 GB \\
4096 & 49.2 ms & 186.6 ms & 324.3 ms & 2.35 GB & 21.75 GB \\
16384 & 47.9 ms & 201.7 ms & 1083.0 ms & 9.35 GB & 28.63 GB \\
\bottomrule
\end{tabular}
}
\end{table}

\subsection{Ablation Studies}
\label{sec:ablation_studies}

\paragraph{Residual retention and tree search.}
Residual mechanism preserves complementary KV pairs in child nodes after salient KV pairs are promoted to parents, while question-guided tree search retrieves relevant evidence from this memory for answering. We examine their individual and joint contributions by selectively enabling each component. When the residual mechanism is disabled, we fuse KV pairs using ToMe-style bipartite soft matching~\citep{bolya2022token} based on key similarity, separately averaging the keys and the values within each matched group. To ablate tree search, we select all root nodes and use only their KV pairs for answering. As shown in Table~\ref{tab:ablation_components}, enabling either component improves accuracy over these vanilla implementations across all three benchmarks, and combining them consistently yields the best performance. These results demonstrate the advantage of our residual retention and question-guided tree search design.

\begin{table}[ht]
\centering
\setlength{\abovecaptionskip}{2pt}
\setlength{\belowcaptionskip}{3pt}
\caption{Ablation study on the key components of ResKV-Tree with Qwen2.5-VL-7B.}
\label{tab:ablation_components}
\resizebox{0.7\textwidth}{!}{
\begin{tabular}{ccccc}
\toprule
Residual Mechanism & Tree Search & StreamingBench & OVO-Bench & MLVU \\
\midrule
$-$ & $-$ & 78.3 & 62.2 & 65.6 \\
$-$ & $\checkmark$ & 79.1 & 63.4 & 66.9 \\
$\checkmark$ & $-$ & 79.9 & 64.7 & 68.0 \\
$\checkmark$ & $\checkmark$ & \textbf{80.5} & \textbf{66.1} & \textbf{69.1} \\
\bottomrule
\end{tabular}
}
\end{table}

\begin{table}[ht]
\centering
\setlength{\abovecaptionskip}{2pt}
\setlength{\belowcaptionskip}{3pt}
\caption{Ablation study on merge strategies of ResKV-Tree with Qwen2.5-VL-7B.}
\label{tab:ablation_merge}
\resizebox{0.8\textwidth}{!}{
\begin{tabular}{ccccc}
\toprule
Spatio-Temporal Redundancy & Saliency & StreamingBench & OVO-Bench & MLVU \\
\midrule
$-$ & $-$ & 79.7 & 65.0 & 67.7 \\
$-$ & $\checkmark$ & 80.1 & 65.3 & 68.1 \\
$\checkmark$ & $-$ & 80.4 & 65.8 & 68.7 \\
$\checkmark$ & $\checkmark$ & \textbf{80.5} & \textbf{66.1} & \textbf{69.1} \\
\bottomrule
\end{tabular}
}
\end{table}

\paragraph{Merge pair selection.}
Merge pair selection combines spatio-temporal redundancy and saliency to determine which roots to consolidate. Spatio-temporal redundancy favors semantically similar and temporally close roots, while saliency prioritizes less salient roots for merging. We examine their contributions by selectively enabling each criterion. As shown in Table~\ref{tab:ablation_merge}, either criterion improves accuracy across the evaluated benchmarks, with spatio-temporal redundancy providing the larger individual gain. Combining them consistently achieves the best performance. These results show the benefit of consolidating related evidence while keeping salient roots independently accessible, supporting the effectiveness of our hierarchical KV-cache construction method for streaming videos.

\begin{table}[ht]
\centering
\setlength{\abovecaptionskip}{2pt}
\setlength{\belowcaptionskip}{3pt}
\caption{Ablation study on KV-NMS strategies of ResKV-Tree with Qwen2.5-VL-7B.}
\label{tab:ablation_kv_nms}
\resizebox{0.6\textwidth}{!}{
\begin{tabular}{lccc}
\toprule
Method & StreamingBench & OVO-Bench & MLVU \\
\midrule
Random & 78.7 & 64.0 & 63.3 \\
Saliency-only & 79.8 & 65.1 & 67.5 \\
Redundancy-only & 79.2 & 65.2 & 66.9 \\
\textbf{Ours} & \textbf{80.5} & \textbf{66.1} & \textbf{69.1} \\
\bottomrule
\end{tabular}
}
\end{table}

\paragraph{Effect of KV-NMS.}
KV-NMS combines saliency-based ordering with value-based redundancy suppression to select KV pairs at each merge. We compare it with random selection, saliency-only selection, and redundancy-only selection under the same retention ratio. Random selection uniformly samples KV pairs, while saliency-only selection retains those with the highest pseudo-question Q-K cosine similarity. Redundancy-only selection randomly orders KV pairs and removes those with the highest maximum V-V cosine similarity to preceding pairs, whereas KV-NMS applies this suppression rule after ordering pairs by saliency. As shown in Table~\ref{tab:ablation_kv_nms}, saliency-only and redundancy-only selection each outperform random selection across the evaluated benchmarks, and KV-NMS consistently achieves the highest accuracy. These results demonstrate the benefit of jointly considering saliency and redundancy for KV pair retention.

\subsection{Visualizations}
\label{sec:visualization}

\begin{figure}[t]
\centering
\includegraphics[width=\textwidth]{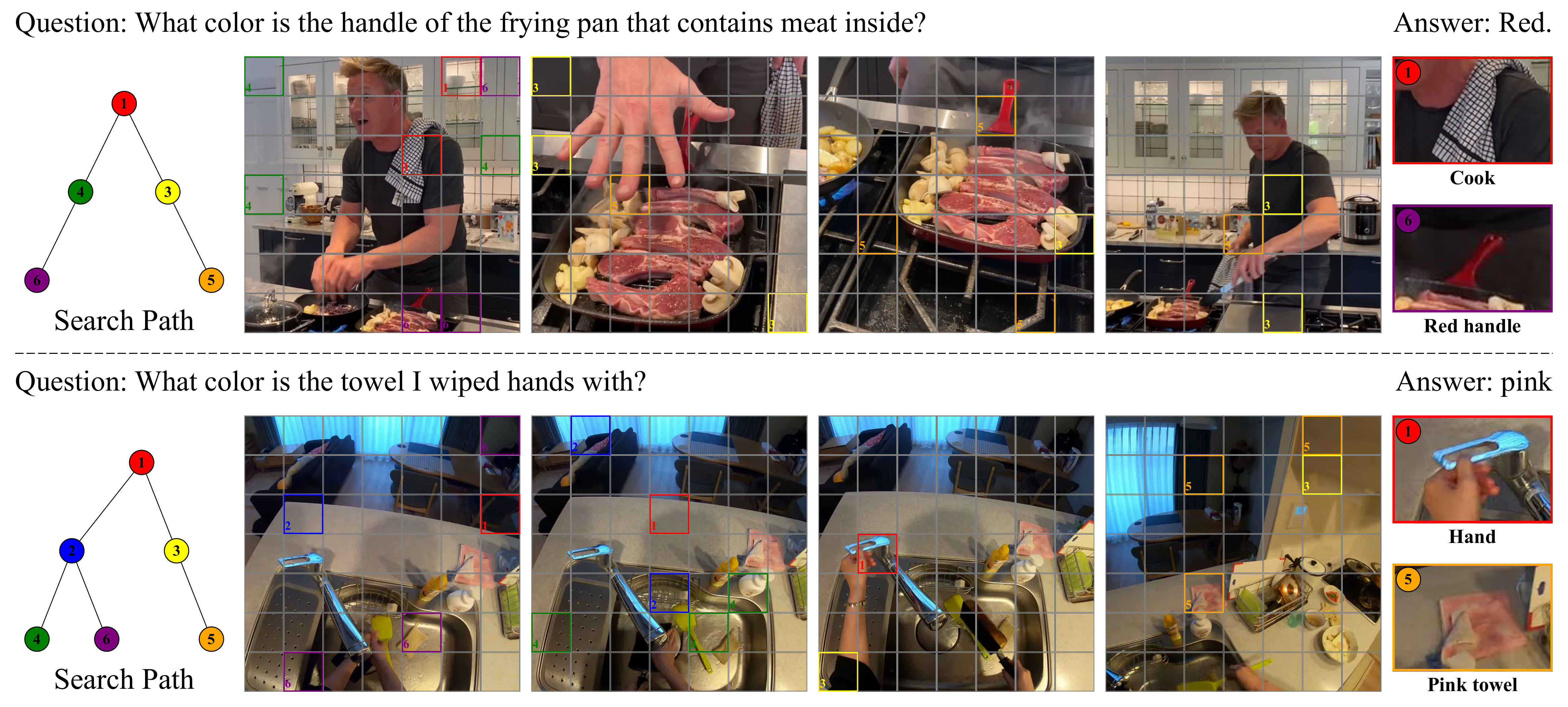}
\vspace{-8pt}
\caption{Two visualization examples of question-guided retrieval in ResKV-Tree. Node numbers indicate the visitation order during best-first search. Patch labels identify the nodes that store the KV pairs corresponding to those spatial locations. The rightmost column highlights salient visual context from node 1 (top) and complementary details from a residual descendant (bottom).}
\label{fig:visualization_main}
\end{figure}

Figure~\ref{fig:visualization_main} presents two visualization examples, each showing four randomly sampled frames and the retrieval path through a randomly selected tree. For clarity, each frame is presented as a $7\times7$ grid. In the first example, residual nodes retain details such as the red pan handle, complementing the salient evidence stored in parent nodes. In the second example, the retrieved evidence links the towel to the hand movements across frames. Together, these examples illustrate how recursively residual storage preserves complementary evidence for question-guided retrieval. Additional examples are presented in Appendix~\ref{sec:additional_visualizations}.

%% file: sec/5_conclusion.tex
\section{Concluding Remarks}
\label{sec:conclusion}

We propose Residual KV-Caching Tree (ResKV-Tree), a hierarchical KV-caching structure for effective and efficient evidence retrieval. ResKV-Tree organizes historical KV pairs into a residual hierarchy, where salient KV pairs in parents and complementary KV pairs in children form non-overlapping sets. KV non-maximum suppression combines key-based saliency with value-based similarity to reduce redundancy within and across video segments. When a question arrives, question-guided hierarchical retrieval assembles representative evidence and relevant residual details into a compact answering cache. Experiments on two streaming and three offline video understanding benchmarks validate the efficacy of our approach, demonstrating consistent performance improvements across three different backbones.

%% file: sec/6_statement.tex
\subsection*{AI use statement}

In this work, we used generative AI tools to assist with code implementation. We did not use generative AI tools for method conceptualization, hypothesis formulation, experimental design, or result interpretation. Synthetic dataset generation, dataset cleaning and reformatting, qualitative and thematic data analysis, and mathematical proof development are not applicable to this work. Additionally, we used generative AI tools for language editing and LaTeX formatting. The authors reviewed and tested the AI-assisted code, reviewed the manuscript text, and verified references against the original sources. All authors take responsibility for the final content of this work, including text, claims, and artifacts produced with the assistance of generative AI.

\subsection*{Ethics statement}

This work adheres to the ICLR Code of Ethics. Our study does not involve human subjects, personal data, or sensitive attributes, and thus does not raise direct privacy or security concerns. The datasets used are publicly available, and we strictly follow their licenses and usage guidelines. No proprietary or non-consensually collected data were employed. We declare no conflicts of interest and ensure compliance with ethical standards in data handling and research integrity.

\subsection*{Reproducibility statement}

We have made extensive efforts to ensure the reproducibility of ResKV-Tree. Sections~\ref{sec:method} and~\ref{sec:experimental_setup} of the main paper describe the residual KV tree construction and question-guided retrieval procedures, backbone models, evaluation benchmarks, and video sampling settings. Additional implementation details are provided in Appendix~\ref{sec:implementation_details}. Our implementation is available on \href{https://github.com/qizhongtan/ResKV-Tree}{GitHub}.

%% file: sec/7_supplementary_material.tex
\clearpage
\appendix

\begin{center}
\Large
\textbf{ResKV-Tree: Residual KV-Caching Tree For \\ Streaming Video Understanding} \\
\vspace{0.5em}
\Large
Supplementary Material
\end{center}

\section{Full Results on StreamingBench and OVO-Bench}
\label{sec:detailed_results}

\subsection{StreamingBench}
\label{sec:streamingbench_results}

\begin{table}[ht]
\centering
\setlength{\abovecaptionskip}{2pt}
\setlength{\belowcaptionskip}{3pt}
\caption{Accuracy comparison on \textit{Real-Time Visual Understanding} task of StreamingBench, which consists of Object Perception (OP), Causal Reasoning (CR), Clips Summarization (CS), Attribute Perception (ATP), Event Understanding (EU), Text-Rich Understanding (TR), Prospective Reasoning (PR), Spatial Understanding (SU), Action Perception (ACP), and Counting (CT). Best results within each backbone group are in bold.}
\label{tab:streamingbench_detailed}
\resizebox{\textwidth}{!}{
\begin{tabular}{lc*{11}{c}}
\toprule
\textbf{Model} & \textbf{\#Frames} & \textbf{OP} & \textbf{CR} & \textbf{CS} & \textbf{ATP} & \textbf{EU} & \textbf{TR} & \textbf{PR} & \textbf{SU} & \textbf{ACP} & \textbf{CT} & \textbf{Avg.} \\
\midrule
\multicolumn{13}{c}{\textit{Offline MLLMs}} \\
\midrule
Video-LLaMA2-7B~\citep{cheng2024videollama} & 32 & 55.86 & 55.47 & 57.41 & 58.17 & 52.80 & 43.61 & 39.81 & 42.68 & 45.61 & 35.23 & 49.52 \\
VILA-1.5-8B~\citep{lin2024vila} & 14 & 53.68 & 49.22 & 70.98 & 56.86 & 53.42 & 53.89 & 54.63 & 48.78 & 50.14 & 17.62 & 52.32 \\
Video-CCAM-14B~\citep{fei2024video} & 96 & 56.40 & 57.81 & 65.30 & 62.75 & 64.60 & 51.40 & 42.59 & 47.97 & 49.58 & 31.61 & 53.96 \\
LongVA-7B~\citep{zhang2024longva} & 128 & 70.03 & 63.28 & 61.20 & 70.92 & 62.73 & 59.50 & 61.11 & 53.66 & 54.67 & 34.72 & 59.96 \\
InternVL-V2-8B~\citep{chen2024internvl} & 16 & 68.12 & 60.94 & 69.40 & 77.12 & 67.70 & 62.93 & 59.26 & 53.25 & 54.96 & 56.48 & 63.72 \\
Kangaroo-7B~\citep{liu2024kangaroo} & 64 & 71.12 & 84.38 & 70.66 & 73.20 & 67.08 & 61.68 & 56.48 & 55.69 & 62.04 & 38.86 & 64.60 \\
LLaVA-NeXT-Video-32B~\citep{liu2024llava} & 64 & 78.20 & 70.31 & 73.82 & 76.80 & 63.35 & 69.78 & 57.41 & 56.10 & 64.31 & 38.86 & 66.96 \\
MiniCPM-V-2.6-8B~\citep{hu2024minicpm} & 32 & 71.93 & 71.09 & 77.92 & 75.82 & 64.60 & 65.73 & 70.37 & 56.10 & 62.32 & 53.37 & 67.44 \\
Qwen2-VL-7B~\citep{wang2024qwen2vl} & 64 & 75.20 & 82.81 & 73.19 & 77.45 & 68.32 & 71.03 & 72.22 & 61.19 & 61.47 & 46.11 & 69.04 \\
\midrule
\multicolumn{13}{c}{\textit{Training-based Online MLLMs}} \\
\midrule
VideoLLM-online-8B~\citep{videollm-online} & 2 fps & 39.07 & 40.06 & 34.49 & 31.05 & 45.96 & 32.40 & 31.48 & 34.16 & 42.49 & 27.89 & 35.99 \\
Flash-VStream-7B~\citep{zhang2025flash} & 1 fps & 25.89 & 43.57 & 24.91 & 23.87 & 27.33 & 13.08 & 18.52 & 25.20 & 23.87 & 48.70 & 23.23 \\
Dispider-7B~\citep{qian2025dispider} & 1 fps & 74.92 & 75.53 & 74.10 & 73.08 & 74.44 & 59.92 & 76.14 & 62.91 & 62.16 & 45.80 & 67.63 \\
TimeChat-Online-7B~\citep{yao2025timechatonline} & 1 fps & 80.22 & 82.03 & 79.50 & 83.33 & 76.10 & 78.50 & 78.70 & 64.63 & 69.60 & 57.98 & 75.36 \\
StreamBridge-7B~\citep{wang2025streambridge} & 1 fps & 84.74 & 82.68 & 88.92 & 89.77 & 77.36 & 85.36 & 84.26 & 69.92 & 71.67 & 35.75 & 77.04 \\
StreamForest-7B~\citep{zeng2026streamforest} & 1 fps & 83.11 & 82.81 & 82.65 & 84.26 & 77.50 & 78.19 & 76.85 & 69.11 & 75.64 & 54.40 & 77.26 \\
ThinkStream-3B~\citep{liu2026thinking} & 2 fps & 83.74 & 70.31 & 76.03 & 82.69 & 76.73 & 78.19 & 76.85 & 70.73 & 74.43 & 45.21 & 75.00 \\
\midrule
\multicolumn{13}{c}{\textit{Training-free Offline-to-Online Methods}} \\
\midrule
LLaVA-OV-7B~\citep{llava-onevision} & 64 & 78.75 & 78.12 & 80.76 & 81.19 & 71.70 & 72.59 & 72.22 & 63.82 & 66.01 & 38.34 & 71.34 \\
\hspace{3pt} + ReKV~\citep{di2025streaming} & 0.5 fps & 76.02 & 81.25 & 77.92 & 76.90 & 66.04 & 66.04 & 69.44 & 60.98 & 64.31 & \textbf{49.22} & 69.22 \\
\hspace{3pt} + LiveVLM~\citep{ning2025livevlm} & 0.5 fps & 81.47 & 78.13 & 83.28 & 79.08 & 69.57 & \textbf{74.14} & 75.00 & 69.11 & 67.71 & 40.41 & 72.92 \\
\hspace{3pt} + StreamKV~\citep{chen2026streamkv} & 0.5 fps & 73.80 & 77.30 & 85.90 & 77.50 & 73.30 & 63.90 & 69.40 & 61.40 & 63.20 & 35.80 & 68.80 \\
\hspace{3pt} + MuKV~\citep{xiao2026mukv} & 0.5 fps & 74.00 & 78.20 & 72.20 & 71.80 & 64.80 & 55.50 & 66.70 & 58.90 & 59.40 & 39.40 & 64.40 \\
\hspace{3pt} + HERMES~\citep{zhang2026hermes} & 0.5 fps & 79.02 & 81.25 & \textbf{87.70} & 80.20 & 69.18 & 71.96 & 73.15 & 66.26 & 69.41 & 43.52 & 73.23 \\
\hspace{3pt} + \textbf{Ours} & 0.5 fps & \textbf{82.02} & \textbf{84.38} & 83.91 & \textbf{81.85} & \textbf{74.84} & 67.91 & \textbf{80.56} & \textbf{73.17} & \textbf{69.97} & 39.90 & \textbf{74.19} \\
\midrule
Qwen2.5-VL-7B~\citep{bai2025qwen25vl} & 1 fps & 77.93 & 76.56 & 78.55 & 80.86 & 76.73 & 76.95 & 80.56 & 65.45 & 65.72 & \textbf{52.85} & 73.31 \\
\hspace{3pt} + HERMES~\citep{zhang2026hermes} & 1 fps & 83.65 & \textbf{81.25} & 88.01 & \textbf{87.46} & 76.73 & 86.60 & 82.41 & 76.02 & 73.94 & 46.63 & 79.44 \\
\hspace{3pt} + \textbf{Ours} & 1 fps & \textbf{87.19} & 78.13 & \textbf{89.91} & 86.14 & \textbf{83.02} & \textbf{87.23} & \textbf{85.19} & \textbf{76.42} & \textbf{75.07} & 44.04 & \textbf{80.48} \\
\midrule
Qwen3-VL-8B~\citep{bai2025qwen3} & 1 fps & 78.32 & 75.00 & 78.55 & 84.62 & 70.44 & 80.25 & 83.33 & 71.54 & 70.45 & \textbf{51.06} & 75.66 \\
\hspace{3pt} + HERMES~\citep{zhang2026hermes} & 2 fps & 84.47 & \textbf{79.69} & 89.91 & 88.78 & 76.73 & 88.16 & \textbf{87.04} & 76.83 & \textbf{79.04} & 49.22 & 81.28 \\
\hspace{3pt} + \textbf{Ours} & 1 fps & \textbf{88.01} & 78.91 & \textbf{91.48} & \textbf{90.76} & \textbf{81.76} & \textbf{90.34} & \textbf{87.04} & \textbf{78.86} & 74.50 & 47.15 & \textbf{82.20} \\
\bottomrule
\end{tabular}
}
\end{table}

StreamingBench~\citep{lin2024streamingbench} evaluates streaming video understanding across three aspects: real-time visual understanding, omni-source understanding, and contextual understanding. We evaluate on its Real-Time Visual Understanding subset, which contains 2495 questions across 498 videos and covers 10 tasks. Table~\ref{tab:streamingbench_detailed} reports the full results for all the 10 tasks.

As shown in Table~\ref{tab:streamingbench_detailed}, ResKV-Tree achieves the highest average accuracy among the compared methods using each backbone and attains the best results on most of the ten tasks within each backbone group. Its Qwen3-VL-8B variant reaches 82.20\% average accuracy, outperforming all listed methods, including training-based online MLLMs. The gains span visual perception, summarization, and reasoning, with particularly strong results in object perception, clips summarization, text-rich understanding, and spatial understanding. These results demonstrate the effectiveness of recursively organizing salient and complementary KV pairs and retrieving question-relevant evidence for diverse streaming understanding tasks.

\subsection{OVO-Bench}
\label{sec:ovobench_results}

\begin{table}[t]
\centering
\setlength{\abovecaptionskip}{2pt}
\setlength{\belowcaptionskip}{3pt}
\caption{Accuracy comparison on \textit{Real-Time Visual Perception} and \textit{Backward Tracing} tasks of OVO-Bench. Real-Time Visual Perception task consists of Optical Character Recognition (OCR), Action Recognition (ACR), Attribute Recognition (ATR), Spatial Understanding (STU), Future Prediction (FPD), and Object Recognition (OJR). Backward Tracing task consists of Episodic Memory (EPM), Action Sequence Identification (ASI), and Hallucination Detection (HLD). Best results within each backbone group are in bold.}
\label{tab:ovobench_detailed}
\resizebox{\textwidth}{!}{
\begin{tabular}{lc*{12}{c}}
\toprule
\multirow{2}{*}{\textbf{Model}} & \multirow{2}{*}{\textbf{\#Frames}} & \multicolumn{7}{c}{\textbf{Real-Time Visual Perception}} & \multicolumn{4}{c}{\textbf{Backward Tracing}} & \textbf{Overall} \\
\cmidrule(lr){3-9} \cmidrule(lr){10-13}
& & OCR & ACR & ATR & STU & FPD & OJR & Avg. & EPM & ASI & HLD & Avg. & Avg. \\
\midrule
\multicolumn{14}{c}{\textit{Offline MLLMs}} \\
\midrule
InternVL-V2-8B~\citep{chen2024internvl} & 64 & 68.46 & 58.72 & 68.97 & 44.94 & 67.33 & 55.98 & 60.73 & 43.10 & 61.49 & 27.41 & 44.00 & 52.37 \\
Qwen2-VL-7B~\citep{wang2024qwen2vl} & 64 & 69.13 & 53.21 & 63.79 & 50.56 & 66.34 & 60.87 & 60.65 & 44.44 & 66.89 & 34.41 & 48.58 & 54.62 \\
LLaVA-Video-7B~\citep{llava-video} & 64 & 69.80 & 59.63 & 66.38 & 50.56 & 72.28 & 61.41 & 63.34 & 51.18 & 64.19 & 9.68 & 41.68 & 52.51 \\
LongVU-7B~\citep{longvu} & 1 fps & 55.70 & 49.54 & 59.48 & 48.31 & 68.32 & 63.04 & 57.40 & 43.10 & 66.22 & 9.14 & 39.49 & 48.45 \\
\midrule
\multicolumn{14}{c}{\textit{Training-based Online MLLMs}} \\
\midrule
VideoLLM-online-8B~\citep{videollm-online} & 2 fps & 8.05 & 23.85 & 12.07 & 14.04 & 45.54 & 21.20 & 20.79 & 22.22 & 18.80 & 12.18 & 17.73 & 19.26 \\
Flash-VStream-7B~\citep{zhang2025flash} & 1 fps & 25.50 & 32.11 & 29.31 & 33.71 & 29.70 & 28.80 & 29.86 & 36.36 & 33.78 & 5.91 & 25.35 & 27.61 \\
Dispider-7B~\citep{qian2025dispider} & 1 fps & 57.72 & 49.54 & 62.07 & 44.94 & 61.39 & 51.63 & 54.55 & 48.48 & 55.41 & 4.30 & 36.06 & 45.31 \\
TimeChat-Online-7B~\citep{yao2025timechatonline} & 1 fps & 75.20 & 46.80 & 70.70 & 47.80 & 69.30 & 61.40 & 61.90 & 55.90 & 59.50 & 9.70 & 41.70 & 51.80 \\
StreamBridge-7B~\citep{wang2025streambridge} & 1 fps & 84.56 & 71.56 & 74.14 & 49.44 & 75.25 & 72.83 & 71.30 & $-$ & $-$ & $-$ & $-$ & $-$ \\
StreamForest-7B~\citep{zeng2026streamforest} & 1 fps & 68.46 & 53.21 & 71.55 & 47.75 & 65.35 & 60.87 & 61.20 & 58.92 & 64.86 & 32.26 & 52.02 & 56.61 \\
Streamo-7B~\citep{xia2026streaming} & 1 fps & 79.19 & 57.80 & 75.00 & 49.44 & 64.36 & 70.11 & 65.98 & 54.55 & 52.03 & 31.72 & 46.10 & 56.04 \\
ThinkStream-7B~\citep{liu2026thinking} & 2 fps & 87.92 & 59.63 & 75.00 & 53.93 & 70.30 & 67.93 & 69.12 & 51.17 & 64.19 & 66.67 & 60.68 & 64.90 \\
\midrule
\multicolumn{14}{c}{\textit{Training-free Offline-to-Online Methods}} \\
\midrule
LLaVA-OV-7B~\citep{llava-onevision} & 64 & 67.79 & 55.05 & 72.41 & 48.31 & 72.28 & 62.50 & 63.06 & 57.24 & 55.41 & 18.28 & 43.64 & 53.35 \\
\hspace{3pt} + ReKV~\citep{di2025streaming} & 0.5 fps & 52.35 & 54.13 & 69.83 & 43.26 & 67.33 & 57.07 & 57.33 & 57.58 & 56.08 & 18.82 & 44.16 & 50.75 \\
\hspace{3pt} + HERMES~\citep{zhang2026hermes} & 0.5 fps & 72.48 & 62.39 & 74.14 & 50.56 & 73.27 & 65.22 & 66.34 & \textbf{60.61} & \textbf{61.49} & 28.49 & 50.20 & 58.27 \\
\hspace{3pt} + \textbf{Ours} & 0.5 fps & \textbf{94.63} & \textbf{77.06} & \textbf{77.59} & \textbf{64.61} & \textbf{78.22} & \textbf{76.09} & \textbf{78.03} & 55.89 & 56.76 & \textbf{38.17} & \textbf{50.27} & \textbf{64.15} \\
\midrule
Qwen2.5-VL-7B~\citep{bai2025qwen25vl} & 1 fps & 67.79 & 55.05 & 67.24 & 42.13 & 66.34 & 60.87 & 59.90 & 51.52 & 58.78 & 23.66 & 44.65 & 52.28 \\
\hspace{3pt} + HERMES~\citep{zhang2026hermes} & 1 fps & 85.23 & 64.22 & 71.55 & 53.37 & 74.26 & 65.22 & 68.98 & 48.48 & \textbf{62.16} & 37.63 & 49.43 & 59.21 \\
\hspace{3pt} + \textbf{Ours} & 1 fps & \textbf{92.62} & \textbf{74.31} & \textbf{81.03} & \textbf{68.54} & \textbf{77.23} & \textbf{79.89} & \textbf{78.94} & \textbf{55.89} & 60.14 & \textbf{43.55} & \textbf{53.19} & \textbf{66.06} \\
\midrule
Qwen3-VL-8B~\citep{bai2025qwen3} & 1 fps & 77.18 & 60.55 & 77.59 & 58.43 & 70.30 & 65.22 & 68.21 & 53.20 & 58.11 & 27.96 & 46.42 & 57.32 \\
\hspace{3pt} + HERMES~\citep{zhang2026hermes} & 2 fps & 87.92 & 74.31 & 79.31 & 56.18 & 70.30 & 71.74 & 73.29 & 55.56 & 67.57 & 24.73 & 49.28 & 61.29 \\
\hspace{3pt} + \textbf{Ours} & 1 fps & \textbf{95.30} & \textbf{85.32} & \textbf{83.62} & \textbf{65.73} & \textbf{79.21} & \textbf{81.52} & \textbf{81.78} & \textbf{56.57} & \textbf{68.24} & \textbf{44.09} & \textbf{56.30} & \textbf{69.04} \\
\bottomrule
\end{tabular}
}
\end{table}

OVO-Bench~\citep{li2025ovobench} evaluates online video reasoning and temporal awareness using 644 videos and approximately 2,800 multiple-choice question-answer pairs. Its 12 tasks are grouped into Real-Time Visual Perception, Backward Tracing, and Forward Active Responding. Since we do not focus on the proactive responding ability of MLLMs in this paper, we evaluate on the Real-Time Visual Perception and Backward Tracing subsets, which assess understanding of current visual inputs and previously observed events, respectively. Table~\ref{tab:ovobench_detailed} reports the full results on these two subsets.

Table~\ref{tab:ovobench_detailed} shows that ResKV-Tree achieves the highest overall accuracy within each backbone group, surpassing HERMES by 5.88, 6.85, and 7.75 percentage points on LLaVA-OV-7B, Qwen2.5-VL-7B, and Qwen3-VL-8B, respectively. It leads all six Real-Time Visual Perception tasks across the three backbone groups, demonstrating consistent benefits for understanding current visual content. On Qwen3-VL-8B, ResKV-Tree further achieves the best results on all three Backward Tracing tasks within the same backbone group and reaches 69.04\% overall accuracy, the highest among all listed methods. These results highlight the value of retaining complementary historical evidence in residual children and retrieving relevant KV pairs according to the question, supporting both real-time perception and reasoning over previously observed events.

\section{Additional Implementation Details}
\label{sec:implementation_details}

\paragraph{Baseline results.}
For the comparisons in Tables~\ref{tab:streaming} and~\ref{tab:offline}, we reproduce the MLVU scores of HERMES with LLaVA-OV-7B and Qwen2.5-VL-7B and the MVBench score of Qwen3-VL-8B. All other baseline results are based on scores reported in prior work. On StreamingBench and OVO-Bench, we use the scores reported by HERMES~\citep{zhang2026hermes} for LLaVA-OV-7B and Qwen2.5-VL-7B and by QUART~\citep{won2026quart} for Qwen3-VL-8B. On the three offline benchmarks, we use the LLaVA-OV-7B scores reported by SelectStream~\citep{ge2026should}. For Qwen2.5-VL-7B, we use the VideoMME and MVBench scores from HERMES and the MLVU score from TimeChat-Online~\citep{yao2025timechatonline}. For Qwen3-VL-8B, we use the VideoMME and MLVU scores reported for full self-attention in StateKV~\citep{eyzaguirre2026linear}.

\subsection{Additional Hyperparameters}
\label{sec:experimental_settings}

After encoding each 16-frame chunk, we compute pseudo-question saliency and apply KV-NMS to compress it to 512 KV pairs per Transformer layer. The retained KV pairs form a leaf node that is inserted into the corresponding layer's forest before any root merging.

We use binary trees with a merge arity of $2$ and maintain at most $N=8$ historical roots per layer. The merge score weights are $(\lambda_D,\lambda_T,\lambda_S)=(1,0.1,0.5)$ for semantic distance, temporal distance, and saliency, respectively, with temporal sensitivity parameter $\tau=2$. During tree construction, KV-NMS uses a pruning ratio of $\alpha=0.5$, removing $\lfloor\frac L2\rfloor$ of the $L$ candidate KV pairs at each merge. We set the parent promotion ratio to $\beta=0.5$, so the $\lfloor\frac {L'}2\rfloor$ most salient pairs among the $L'$ retained KV pairs are promoted to the parent, while the others remain in the residual children. Following HERMES's 4K budget setting, we set the historical retrieval budget to $B=4096$ KV pairs per layer.

\begin{table}[t]
\centering
\setlength{\abovecaptionskip}{2pt}
\setlength{\belowcaptionskip}{3pt}
\caption{Ablation on tree arity with Qwen2.5-VL-7B. The baseline denotes Qwen2.5-VL-7B without ResKV-Tree.}
\label{tab:ablation_arity}
\resizebox{0.5\textwidth}{!}{
\begin{tabular}{lccc}
\toprule
Method & StreamingBench & OVO-Bench & MLVU \\
\midrule
baseline & 73.3 & 52.3 & 66.9 \\
$n=2$ & \textbf{80.5} & \textbf{66.1} & \textbf{69.1} \\
$n=3$ & 80.1 & 65.2 & 68.4 \\
$n=4$ & 79.8 & 65.0 & 68.5 \\
\bottomrule
\end{tabular}
}
\end{table}

To evaluate the default merge arity, Table~\ref{tab:ablation_arity} compares binary, ternary, and quaternary merging. Binary merging achieves the highest accuracy on all three benchmarks.

\subsection{Pseudo-question Sensitivity}
\label{sec:pseudo_question_sensitivity}

\begin{table}[ht]
\centering
\setlength{\abovecaptionskip}{2pt}
\setlength{\belowcaptionskip}{3pt}
\caption{Sensitivity to the pseudo-question with Qwen2.5-VL-7B. Best results are in bold.}
\label{tab:pseudo_question_sensitivity}
\resizebox{0.6\textwidth}{!}{
\begin{tabular}{lccc}
\toprule
Setting & StreamingBench & OVO-Bench & MLVU \\
\midrule
General & \textbf{80.5} & 66.1 & 69.1 \\
Local & 80.4 & 65.8 & 68.9 \\
Global & 80.3 & 66.0 & \textbf{69.3} \\
Local + Global & \textbf{80.5} & \textbf{66.3} & 68.5 \\
\bottomrule
\end{tabular}
}
\end{table}

Table~\ref{tab:pseudo_question_sensitivity} evaluates the sensitivity of ResKV-Tree to the pseudo-question used for saliency estimation. We compare the general prompt (\textit{What happens in the video?}) with a local prompt (\textit{Describe the current scene in detail, focusing on specific objects, fine-grained actions, and spatial relationships.}), a global prompt (\textit{Summarize the video narrative, identifying main characters, key events, timeline changes, and the overall theme.}), and their concatenation (Local + Global). Performance remains comparable across these variants on all three benchmarks, suggesting limited sensitivity to the evaluated pseudo-questions. We therefore use the concise general prompt as the default.

\subsection{KV Budget Ablation}
\label{sec:kv_budget_ablation}

\begin{table}[ht]
\centering
\setlength{\abovecaptionskip}{2pt}
\setlength{\belowcaptionskip}{3pt}
\caption{Ablation on the historical KV retrieval budget with Qwen2.5-VL-7B. Best results are in bold.}
\label{tab:kv_budget_ablation}
\resizebox{0.55\textwidth}{!}{
\begin{tabular}{cccc}
\toprule
KV Budget & StreamingBench & OVO-Bench & MLVU \\
\midrule
512 & 80.0 & 65.2 & 63.5 \\
1024 & 80.1 & 65.7 & 64.2 \\
2048 & 80.2 & 65.8 & 67.0 \\
4096 & \textbf{80.5} & 66.1 & 69.1 \\
8192 & 80.4 & \textbf{66.3} & \textbf{69.5} \\
\bottomrule
\end{tabular}
}
\end{table}

Table~\ref{tab:kv_budget_ablation} compares historical retrieval budgets from 512 to 8192 KV pairs per layer. Increasing the budget improves MLVU accuracy more substantially than accuracy on the two streaming benchmarks. Increasing $B$ from 4096 to 8192 yields only small gains on OVO-Bench and MLVU, with a slight decrease on StreamingBench, while allowing more historical KV pairs into the answering context. We therefore use $B=4096$ to balance accuracy and answering cost.

\subsection{Evidence Distribution and Search Behavior}
\label{sec:evidence_search_analysis}

\begin{table}[ht]
\centering
\setlength{\abovecaptionskip}{2pt}
\setlength{\belowcaptionskip}{3pt}
\caption{Mean depth of KV pairs stored in the trees ranked by actual-question saliency on OVO-Bench, with roots at depth 1.}
\label{tab:evidence_depth}
\resizebox{0.8\textwidth}{!}{
\begin{tabular}{lcccccc}
\toprule
Metric & Top 1\% & Top 5\% & Top 10\% & Top 20\% & Bottom 20\% & All \\
\midrule
Mean depth & 1.13 & 1.69 & 2.13 & 2.95 & 6.34 & 4.86 \\
\bottomrule
\end{tabular}
}
\end{table}

To examine how the pseudo-question-based tree organization aligns with actual-question relevance, we analyze trees of height at least 3 on OVO-Bench using Qwen2.5-VL-7B. We rank the KV pairs stored in these trees by their saliency with respect to the actual question and report the mean depth of each subset in Table~\ref{tab:evidence_depth}, with roots at depth 1. The top-ranked subsets lie closer to the roots than the bottom 20\% and the full set of KV pairs. This distribution suggests that pseudo-question-based construction places highly question-relevant evidence earlier in the retrieval hierarchy.

We further analyze question-guided search on OVO-Bench. With roots at depth 1, the average search depth is 3.17 and the average number of visited nodes is 28.53. The search depth corresponds to 46.27\% of the corresponding tree height on average. These statistics show that retrieval extends beyond the roots to access evidence retained in residual children.

\subsection{Cross-layer KV Cache Length Alignment}
\label{sec:cache_alignment}

Each layer searches its residual KV trees independently and collects complete nodes until the historical candidate length reaches the stopping threshold $B$ or the queue is exhausted. The complete final node can take the candidate length beyond $B$, and candidate lengths can differ across layers. Before cache assembly, we align these lengths to a common target. Let $H_\ell$ denote the historical candidate length returned by layer $\ell$. We set
\begin{equation}
    H^\star=\min\!\left(B,\min_\ell H_\ell\right).
    \label{eq:history_target}
\end{equation}
We first stably order each layer's historical candidates by their source temporal coordinates, then apply KV-NMS using the current question's saliency and target $L'=H^\star$. Layers already at this target retain their candidates in full. This implementation step aligns the historical cache lengths across layers within the answering budget while preserving the stored trees.

\section{Algorithms}
\label{sec:algorithms}

Algorithms~\ref{alg:residual_construction}, \ref{alg:kv_nms}, and~\ref{alg:question_retrieval} detail residual KV tree construction, KV-NMS, and question-guided retrieval, respectively. We use the notation of Section~\ref{sec:method}. Each node stores its current KV pairs, their source coordinates and pseudo-question saliency scores, its frame interval, and references to its children. All subset and concatenation operations preserve these attributes. Construction is performed independently for each Transformer layer, and KV-NMS is shared by construction and retrieval-time length alignment.

Algorithm~\ref{alg:question_retrieval} retains the complete final node even when its inclusion exceeds $B$, then applies the common target in Equation~\ref{eq:history_target}. Empty nodes receive the highest priority so that their residual descendants remain accessible. Queue ties are resolved by frame interval and node identifier. Retrieval and length alignment operate on temporary copies of the selected KV pairs and preserve the stored forests.

\begin{algorithm}[H]
\caption{Residual KV Tree Construction}
\label{alg:residual_construction}
\small
\begin{algorithmic}[1]
\Require Layer forest $\mathcal{T}_\ell$, new historical leaf $u$, root limit $N$, pruning ratio $\alpha$, promotion ratio $\beta$
\Ensure Updated residual KV forest $\mathcal{T}_\ell$
\State Insert $u$ into the roots of $\mathcal{T}_\ell$
\While{$|\operatorname{Roots}(\mathcal{T}_\ell)| > N$}
    \State Compute root descriptors, mean saliency, and normalized temporal midpoints
    \State $(n,m) \gets \arg\min_{n\ne m} J(n,m)$ over current root pairs using Equation~\ref{eq:merge_cost}
    \State $\mathcal{C} \gets \operatorname{Concat}(\operatorname{KV}(n),\operatorname{KV}(m))$
    \State $L \gets |\mathcal{C}|$, $L' \gets L-\lfloor\alpha L\rfloor$
    \State $\mathcal{I}_n,\mathcal{I}_m \gets$ indices in $\mathcal{C}$ originating from $n$ and $m$
    \State $\mathcal{I}_r \gets \Call{KV-NMS}{\mathcal{C},s^{\mathrm{pseudo}},L'}$ \Comment{Algorithm~\ref{alg:kv_nms}}
    \State $p \gets \lfloor\beta L'\rfloor$
    \State $\mathcal{P} \gets$ indices of the $p$ highest-saliency KV pairs in $\mathcal{I}_r$
    \State $\mathcal{R}_n \gets (\mathcal{I}_r\cap\mathcal{I}_n)\setminus\mathcal{P}$
    \State $\mathcal{R}_m \gets (\mathcal{I}_r\cap\mathcal{I}_m)\setminus\mathcal{P}$
    \State Replace the KV pairs of $n$ and $m$ with $\mathcal{C}[\mathcal{R}_n]$ and $\mathcal{C}[\mathcal{R}_m]$
    \State Preserve the existing descendants of $n$ and $m$
    \State Create parent $v$ with KV pairs $\mathcal{C}[\mathcal{P}]$ and children $(n,m)$
    \State $[a_v,b_v) \gets [\min(a_n,a_m),\max(b_n,b_m))$
    \State $\operatorname{level}(v) \gets 1+\max(\operatorname{level}(n),\operatorname{level}(m))$
    \State Replace roots $n,m$ with $v$ in $\mathcal{T}_\ell$
\EndWhile
\State \Return $\mathcal{T}_\ell$
\end{algorithmic}
\end{algorithm}

\begin{algorithm}[H]
\caption{KV Non-Maximum Suppression}
\label{alg:kv_nms}
\small
\begin{algorithmic}[1]
\Require KV pairs $\mathcal{C}$, saliency scores $s$, target count $M$ with $0\le M\le|\mathcal{C}|$
\Ensure Retained index set $\mathcal{I}$ in the original input order
\Function{KV-NMS}{$\mathcal{C},s,M$}
    \State $L \gets |\mathcal{C}|$
    \If{$M=0$} \State \Return $\emptyset$ \EndIf
    \State $\pi \gets$ stable descending sort of indices by $s$
    \State $\mathbf{v}_i \gets$ values of KV pair $i$ concatenated across KV heads
    \State $d_1 \gets -\infty$
    \For{$r=2,\ldots,L$}
        \State $d_r \gets \max_{u<r}\cos(\mathbf{v}_{\pi(r)},\mathbf{v}_{\pi(u)})$
    \EndFor
    \State $\mathcal{D} \gets$ the $L-M$ ranks with largest $d_r$, breaking ties by larger rank $r$
    \State $\mathcal{I} \gets \{\pi(r): r\notin\mathcal{D}\}$, sorted by original input index
    \State \Return $\mathcal{I}$
\EndFunction
\end{algorithmic}
\end{algorithm}

\section{Additional Visualizations}
\label{sec:additional_visualizations}

\begin{figure}[htbp]
\centering
\includegraphics[width=\textwidth]{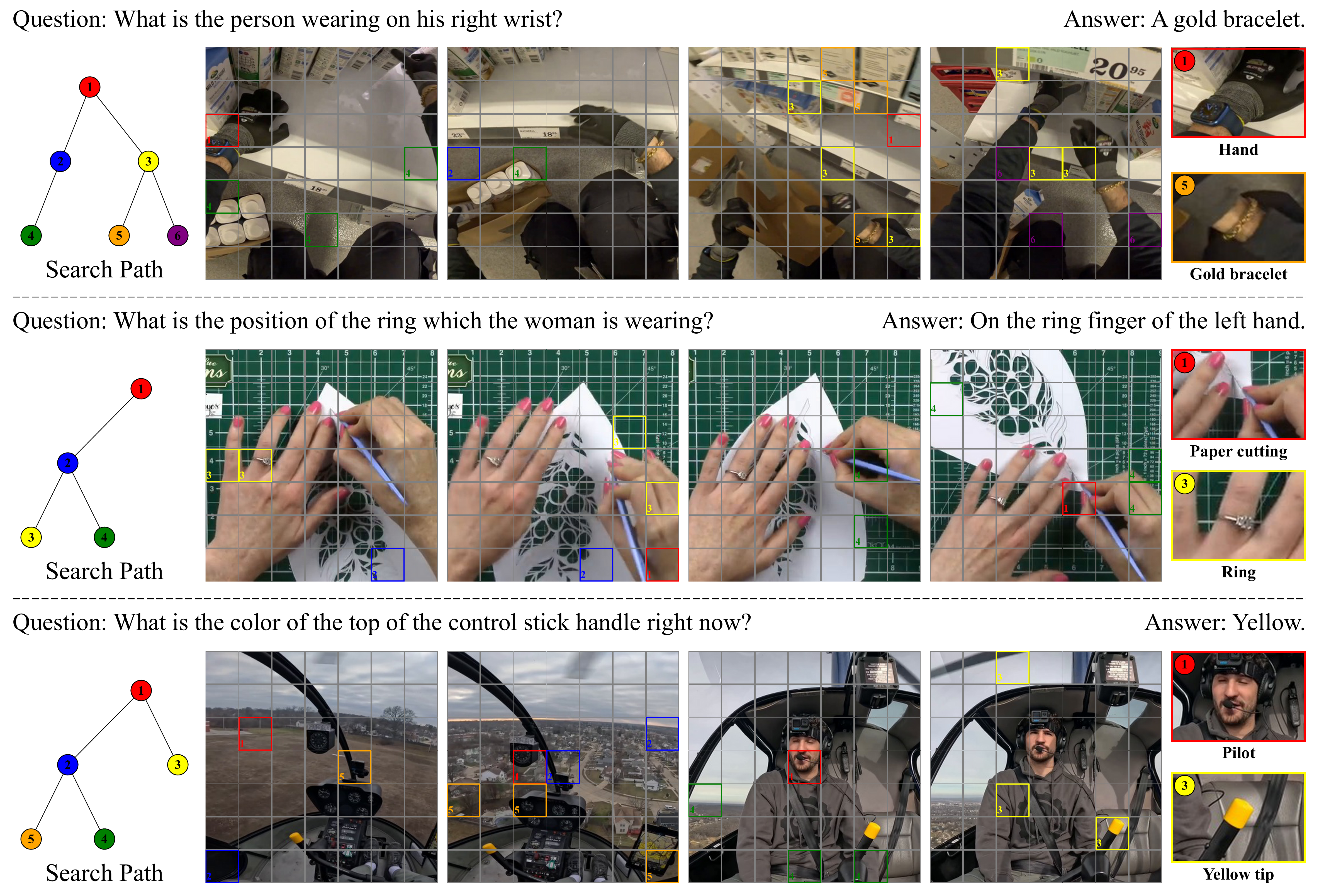}
\caption{Additional visualization examples of question-guided retrieval in ResKV-Tree for questions about a bracelet (top), a ring (middle), and a control-stick handle (bottom). Each example shows four randomly sampled frames and the retrieval path through one tree in a randomly selected Transformer layer. Each frame uses a $7\times7$ grid, with patch labels identifying the tree nodes holding KV pairs from those locations. The rightmost column follows the same convention as in Figure~\ref{fig:visualization_main}.}
\label{fig:visualization_additional}
\end{figure}

Figure~\ref{fig:visualization_additional} provides further examples of retrieving small visual details together with their surrounding context, using the same frame sampling, layer selection, and patch annotation procedure as Section~\ref{sec:visualization}. In the bracelet example, the retrieved regions include the hands and wrists during interactions with store products, providing evidence for identifying the accessory on the right wrist. In the ring example, regions associated with residual node 3 cover the fingers and ring, complementing the root regions around the ongoing craft activity. In the control-stick example, residual node 3 includes the yellow handle top, while other nodes retain regions of the cockpit, pilot, and exterior scene. The target details thus occur at different locations within the retrieved trees. These examples illustrate why retaining complementary KV pairs in residual children is useful: question-relevant attributes remain individually accessible alongside the salient evidence stored in parents.

\begin{algorithm}[H]
\caption{Question-Guided Retrieval}
\label{alg:question_retrieval}
\small
\begin{algorithmic}[1]
\Require Layer forests $\{\mathcal{T}_\ell\}$, user question $x$, historical KV budget $B>0$
\Ensure Retrieved historical KV pairs $\{\mathcal{H}_\ell\}$ with a common length at most $B$
\State Compute layerwise pre-RoPE question queries $\{\bar{\mathbf{q}}_{\ell,h}\}$ from $x$
\For{each Transformer layer $\ell$}
    \State $\mathcal{Q} \gets$ empty max-priority queue, $\mathcal{H}_\ell \gets [\,]$, $c \gets 0$
    \For{each root $n$ of $\mathcal{T}_\ell$}
        \State Score and enqueue $n$ using \Call{NodeScore}{$n,x,\ell$}
    \EndFor
    \While{$\mathcal{Q}\ne\emptyset$ and $c<B$}
        \State $n \gets \operatorname{PopMax}(\mathcal{Q})$
        \State Append all current KV pairs of $n$ and their question saliency to $\mathcal{H}_\ell$
        \State $c \gets c+|\operatorname{KV}(n)|$
        \If{$c\ge B$} \State \textbf{break} \EndIf
        \For{each child $v$ of $n$}
            \State Score and enqueue $v$ using \Call{NodeScore}{$v,x,\ell$}
        \EndFor
    \EndWhile
    \State Stably sort $\mathcal{H}_\ell$ by source temporal coordinates
\EndFor
\State $H^\star \gets \min(B,\min_\ell|\mathcal{H}_\ell|)$
\For{each Transformer layer $\ell$}
    \State $\mathcal{I}_\ell \gets \Call{KV-NMS}{\mathcal{H}_\ell,s^{x}_\ell,H^\star}$
    \State $\mathcal{H}_\ell \gets \mathcal{H}_\ell[\mathcal{I}_\ell]$
\EndFor
\State \Return $\{\mathcal{H}_\ell\}$
\Function{NodeScore}{$n,x,\ell$}
    \If{$|\operatorname{KV}(n)|=0$} \State \Return $+\infty$ \EndIf
    \State Compute and cache question saliency $s^x_{\ell,i}$ for $i\in\mathcal{I}_n$ using Equation~\ref{eq:token_saliency}
    \State \Return $|\mathcal{I}_n|^{-1}\sum_{i\in\mathcal{I}_n}s^x_{\ell,i}$
\EndFunction
\end{algorithmic}
\end{algorithm}

